\documentclass[10pt,twocolumn,letterpaper]{article}
\usepackage{cvpr}
\usepackage[T1]{fontenc}
\usepackage{amsmath,amssymb,graphicx,booktabs}
\usepackage[numbers,sort&compress]{natbib}
\usepackage[table]{xcolor}
\definecolor{referenceblue}{RGB}{235,243,248}
\definecolor{ablrefgray}{RGB}{245,245,245}
\usepackage{tabularx}
\usepackage{etoolbox}
\definecolor{cvprblue}{rgb}{0.21,0.49,0.74}
\usepackage[pagebackref,breaklinks,colorlinks,allcolors=cvprblue]{hyperref}
\hypersetup{
  pdftitle={MotionX: Motion Deblurring through Exposure Decomposition},
  pdfauthor={Yu Liang, Yueqian Lin, Lixun Zhang, Lichen Zhu, Hai Helen Li, Yiran Chen}
}
\newcommand{\method}{MotionX}
\title{MotionX: Motion Deblurring through Exposure Decomposition}
\author{%
  \rule{0pt}{1.35em}Yu~Liang, Yueqian~Lin, Lixun~Zhang, Lichen~Zhu, Hai~Helen~Li, Yiran~Chen\\
  Duke University%
}
\date{}

\makeatletter
\apptocmd{\@maketitle}{%
  \begin{center}
    \begin{minipage}{\textwidth}
      \centering
      \includegraphics[width=\linewidth]{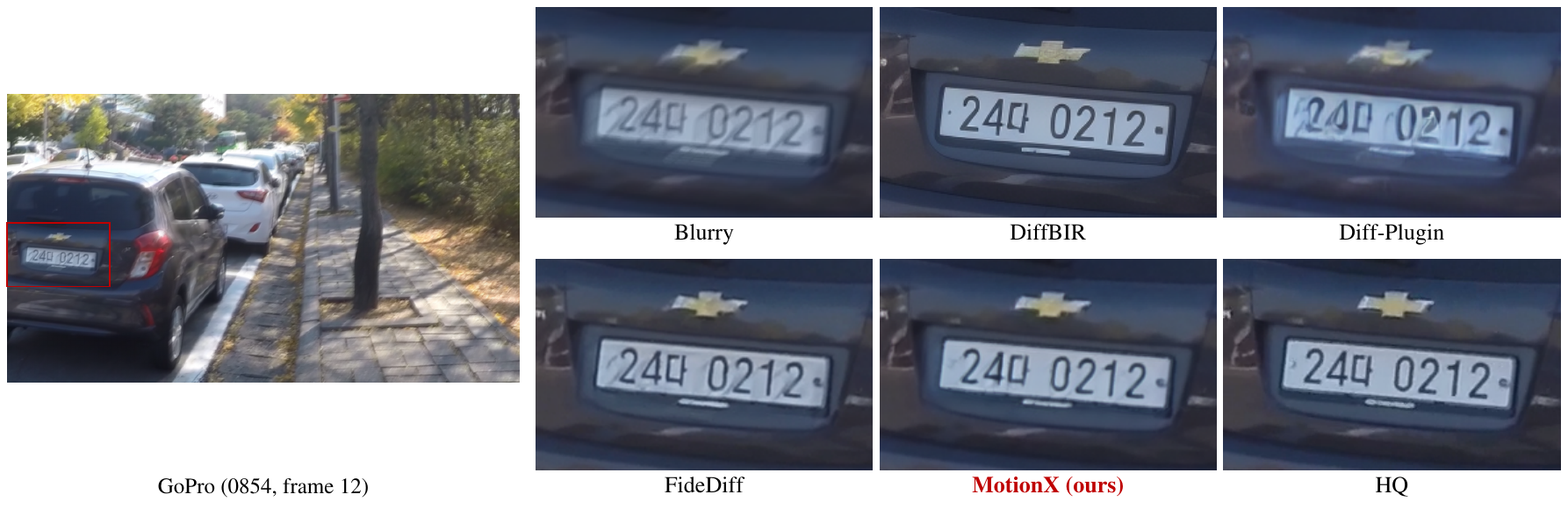}
      
      \captionof{figure}{\textbf{Single-image motion deblurring on GoPro.}
      The red box marks the vehicle detail enlarged at right. HQ is the sharp reference image.}
      \label{fig:teaser}
    \end{minipage}
  \end{center}
}{}{\PackageError{motionx}{Unable to insert title figure}{}}
\makeatother

\begin{document}
\maketitle
\begingroup\setlength{\parskip}{0pt}
\begin{abstract}
A motion-blurred photograph records average appearance over an exposure,
whereas deblurring asks what the scene looked like at its center.
We present \method{}, which estimates both quantities from a single RGB
image. At each pixel, it predicts a mean color and a positive piecewise
function whose learned segment widths describe when appearance changes.
Normalizing the function by its analytic integral gives it the predicted
mean before clipping. Sharp subframes supervise values at individual
times, and their averages supervise intervals of the same function.
One backbone evaluation supplies all parameters for a single center-image
readout. Among the five generative-prior methods compared, MotionX
achieves the lowest DISTS on GoPro, HIDE, and RealBlur-R. On one NVIDIA
RTX A6000, mean latency is 0.810 s on GoPro and 0.436 s on RealBlur-R,
the lowest among six timed implementations. We also introduce BlurScope
for controlled evaluation. There, reading the exposure center improves
PSNR by 2.046 dB over the model's jointly trained RGB reference.
\end{abstract}\par\endgroup

\section{Introduction}
\label{sec:intro}

A motion-blurred photograph combines scene appearances recorded over a
finite exposure. Classical camera-shake models relate the observation to
an unknown sharp image and blur process~\cite{fergus2006shake,whyte2012nonuniform}.
Moving objects and occlusion further make this integration spatially
varying~\cite{nah2017deblur,shen2019hide}.
Single-image deblurring seeks a sharp image from this mixture, although
the observation does not uniquely determine the scene at any
instant~\cite{levin2009blind}.
The challenge is therefore both to infer missing detail and to constrain
how the reconstruction relates to the recorded exposure.

Restoration networks use spatial context and learned blur priors to
recover sharp structure~\cite{zamir2022restormer,chen2023hidiff,fang2023ufpnet,mao2024adarevd}.
Generative-prior methods draw on pretrained image models to reconstruct
detail~\cite{lin2024diffbir,wu2024osediff,liu2024diffplugin,liu2026fidediff}.
Both approaches face a question specific to motion blur: how should a
single sharp prediction relate to all the appearances recorded during
the exposure?

Consider a dark object crossing a bright background. If it covers a
pixel for one quarter of the exposure, that pixel has the same average
intensity whether the object passes early or straddles the center.
Yet its center color belongs to the background in the first case and
to the object in the second. Neighboring edges can help resolve the
ambiguity. The average alone cannot.

MotionX separates two questions at each pixel. What mean color explains
the observation, and how is appearance distributed around that mean
during the exposure? The model predicts the mean from the blurred
image and describes the relative variation with a positive piecewise
function. Segment widths determine how much of the exposure each piece
occupies. RGB coefficients describe how a surface's appearance changes within each piece. Because the
widths vary spatially, that transition can occur at different times in
neighboring pixels.

The link between these predictions is analytic. Dividing the function
by its integral gives it unit average; multiplying by the predicted mean
then fixes its average color. A correction at the center thus belongs to
an appearance function with a specified exposure average. During
training we can ask two complementary questions of that function:
whether it agrees with a sharp subframe at a particular instant and
whether its average over part of the exposure agrees with the
corresponding subframes. This second comparison is informative even
when the predicted and observed full-exposure means agree.

\method{} uses a pretrained image backbone to estimate the representation
from one blurred input. A single evaluation at the exposure center returns the deblurred photograph; no sequence of frames has to be rendered.

We evaluate a single GoPro-trained model on GoPro, HIDE, RealBlur-J,
and RealBlur-R. PSNR and SSIM assess fidelity to the sharp target;
learned perceptual distances assess agreement in feature
space~\cite{blau2018tradeoff,zhang2018lpips,ding2020dists}.
These criteria give different rankings. Within the generative-prior
group, MotionX achieves the lowest DISTS on three datasets, while
FideDiff has the lowest LPIPS on all four. We therefore report the
metrics individually alongside single-image latency. A second
evaluation asks a more specific question about the design: what does
the exposure-center readout contribute beyond the RGB reference that
already guides it? BlurScope provides matched sharp targets and known
motion magnitudes for comparing the two outputs on the same inputs.

Our contributions are threefold. First, we introduce a per-pixel exposure
representation that assigns separate parameters to mean color, segment
duration, and within-segment appearance while preserving the predicted
mean analytically. Second, we train its point values and interval averages
jointly and restore a single sharp image with one center-time readout.
Third, we introduce BlurScope to measure how the contribution of this
readout changes with motion, complementing the quality and runtime
comparisons on public data.

\section{Related Work}
\label{sec:related}

\subsection{Single-Image Motion Deblurring}
Restormer~\cite{zamir2022restormer} adapts attention to high-resolution
image restoration. HI-Diff~\cite{chen2023hidiff} combines a compact
latent diffusion model with hierarchical feature integration for
deblurring. UFPNet~\cite{fang2023ufpnet} uses a flow-based motion prior
and uncertainty-aware non-uniform kernel estimation.
AdaRevD~\cite{mao2024adarevd} uses reversible decoding and adaptive
patch exiting. These four methods provide restoration-based reference scores in our benchmarks. Concurrent DeMoE~\cite{feijoo2026demoe} routes
features through a mixture of experts for different blur types.
MotionX places an additional constraint on the
output itself by relating its value at the exposure center to averages
over the same exposure.

\subsection{Generative Priors for Image Restoration}
Diffusion and score-based models learn generative priors by reversing a
noising process~\cite{ho2020ddpm,song2021sde};
latent diffusion operates in an autoencoder's feature space~\cite{rombach2022ldm}. DiffBIR~\cite{lin2024diffbir} combines an
initial restoration stage with conditioned diffusion for detail recovery.
OSEDiff~\cite{wu2024osediff} adapts pretrained diffusion for one-step
super-resolution; the compared deblurring version is retrained by
FideDiff. Diff-Plugin~\cite{liu2024diffplugin} uses task-specific
plugins. FideDiff~\cite{liu2026fidediff} learns consistent clean-image
predictions across progressively blurred observations, with kernel
conditioning and timestep prediction. OSDD~\cite{liu2025osdd} also performs one-step
deblurring, using an enhanced autoencoder and dynamic adapters.
Flow matching~\cite{lipman2023flow} and rectified flow~\cite{liu2023rectified}
provide generative transport objectives, scaled to high-resolution image
transformers~\cite{esser2024scaling}. In MotionX, time indexes the camera exposure. All positions use one set of predicted RGB coefficients.

\begin{figure*}[!t]
    \centering
    \includegraphics[width=\textwidth]{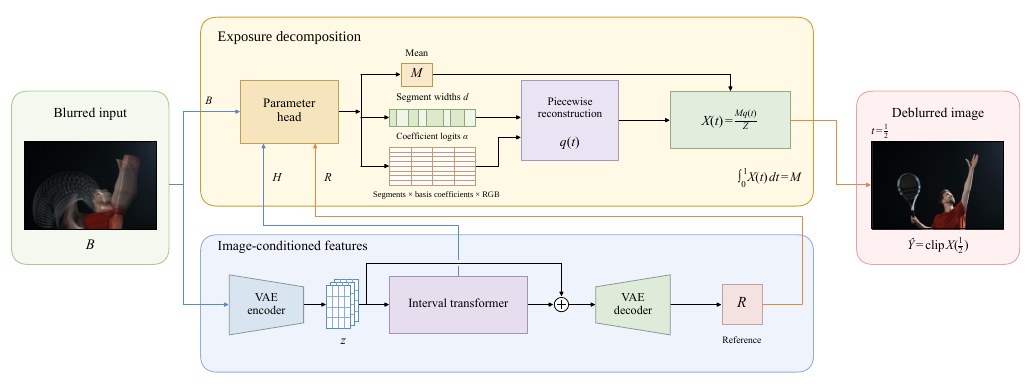}
    \caption{\textbf{Single-image motion deblurring through exposure decomposition.}
        Transformer features $H$, the blurred input $B$, and the decoded RGB
    reference $R$ condition the exposure head. Its mean $M$, widths $d$,
    and coefficients $\alpha$ define the appearance at each pixel.
    The center readout gives the sharp image $\widehat Y$; the integral
    over the full exposure equals $M$ before clipping.}

    \label{fig:method}
\end{figure*}

\subsection{Exposure Representations for Deblurring}
Exposure-aware restoration predates our formulation.
Ji et al.~\cite{ji2024crossshutter} combine global- and rolling-shutter
observations to disambiguate blur decomposition.
ExpRDiff~\cite{yang2024exprdiff} uses an auxiliary short-exposure image
to guide local deblurring. These methods gain information from an
additional observation, whereas MotionX takes one blurred RGB image.
Pang et al.~\cite{pang2025temporal} model temporal averaging through a
video-diffusion inverse problem, iteratively reconstructing latent video.
Concurrent PickMoment~\cite{shin2026pickmoment} learns interval-mean
predictions for deblurring and temporal queries. Our formulation instead
predicts finite piecewise RGB parameters, normalizes their integral
analytically, and reads the center image in one backbone evaluation.

MotionX obtains temporal supervision from sharp subframes during
training. At inference, it must estimate the center appearance from the
spatial evidence in one photograph.

\section{Method}
\label{sec:method}

Given a blurred image $B\in[0,1]^{H\times W\times3}$, we predict a sharp
image at its exposure center. Figure~\ref{fig:method} summarizes the
image-conditioned representation and readout.

\subsection{Exposure Formation and Decomposition}
\label{sec:exposure}

Let $t\in[0,1]$ denote normalized exposure time. Under a linear camera
response and a uniform shutter, a blurred image averages the sharp
appearances over this interval. For ordinary RGB images, camera
processing and discrete exposure synthesis make this an approximation.
We use this formation model to structure a prediction learned from
paired observations and subframes.

For pixel $p$ and color channel $c$, let $M_{p,c}>0$ describe the mean
appearance and let $q_{p,c}(t)>0$ describe its relative variation. Define
\begin{equation}
\begin{aligned}
 X_{p,c}(t)&=M_{p,c}\frac{q_{p,c}(t)}{Z_{p,c}},
 &Z_{p,c}&=\int_0^1q_{p,c}(u)\,\mathrm du.
\end{aligned}
\label{eq:decomposition}
\end{equation}
By construction,
\begin{equation}
 X_{p,c}(t)>0,\qquad \int_0^1X_{p,c}(t)\,\mathrm dt=M_{p,c}.
\label{eq:mean_identity}
\end{equation}
Equivalently, the deviation $r(t)=X(t)-M$ has zero exposure
integral. This identity concerns the unclipped representation, not a
hard equality between the observed RGB input and the mean of clipped
predictions. We learn $M$ and softly penalize its difference from $B$,
allowing for departures from ideal linear exposure formation.

\subsection{Piecewise Appearance Representation}
\label{sec:piecewise}

We describe local changes in appearance using $K$ segments rather than
a single global polynomial. Their widths vary across pixels and are
shared across RGB channels. Given width logits $\ell_p$, define
\begin{equation}
\begin{aligned}
 d_{p,k}&=d_{\min}+(1-Kd_{\min})\operatorname{softmax}(\ell_p)_k,\\
 b_{p,k}&=\sum_{r=1}^{k}d_{p,r},\qquad b_{p,0}=0,
\end{aligned}
\label{eq:widths}
\end{equation}
where $0<d_{\min}<1/K$ bounds each segment away from zero.
Thus every width is positive and $b_{p,K}=1$.
Within segment $k$, the local coordinate is
$u=(t-b_{p,k-1})/d_{p,k}$. Each color channel uses a positive degree-$J$
Bernstein expansion~\cite{farouki2012bernstein}:
\begin{equation}
\begin{aligned}
 q_{p,c}(t)&=\sum_{j=0}^{J}a_{p,c,k,j}\,\mathcal B_j^J(u),\\
 a_{p,c,k,j}&=\exp(\alpha_{p,c,k,j}),\\
 \mathcal B_j^J(u)&=\binom{J}{j}u^j(1-u)^{J-j}.
\end{aligned}
\label{eq:piecewise_curve}
\end{equation}
Coefficients are independent across segments. Within a segment, the
Bernstein basis functions are nonnegative and sum to one, so each
channel value of $q$ lies between the smallest and largest of its
coefficients on that segment. At a boundary, the next piece may begin
at a different value. This permits a change of visible surface at a
pixel without requiring such a change at its neighbors. A boundary
uses the segment to its right, except at $t=1$, which uses the last
segment. This convention determines the center readout when a boundary
falls exactly at $t=1/2$; it has no effect on any interval integral.

Since each Bernstein basis function integrates to $1/(J+1)$, the
normalizer has the closed form
\begin{equation}
 Z_{p,c}=\frac{1}{J+1}\sum_{k=1}^{K}d_{p,k}\sum_{j=0}^{J}a_{p,c,k,j}.
\label{eq:normalizer}
\end{equation}
For $s<t$, the same parameters define the interval readout
\begin{equation}
 \overline X_{[s,t]}=\frac{1}{t-s}\int_s^tX(u)\,\mathrm du,
 \qquad \overline X_{[s,s]}=X(s).
\label{eq:interval_mean}
\end{equation}
To compute an interval readout, we split the requested interval at
every segment boundary it crosses, integrate each piece over its
overlap, and divide the sum by the interval length. A short interval
may use only part of one polynomial; the full exposure uses them all
and returns $M$. If two adjacent intervals are joined, their
duration-weighted average is exactly the readout of their union before
clipping. This property follows from integration and holds for every
set of predicted coefficients. Appendix~\ref{app:interval} derives the expression for an interval that straddles a boundary.

\subsection{Image-Conditioned Parameter Prediction}
\label{sec:parameter_prediction}

The network estimates the complete representation from $B$ in one
backbone evaluation. A VAE encoder $E$~\cite{kingma2014vae},
transformer $T_\theta$~\cite{vaswani2017attention}, and decoder $D$ produce
an RGB reference:
\begin{equation}
\begin{aligned}
 z&=E(2B-1),&\widetilde z&=z+T_\theta(z;0,0),\\
 R&=\frac{D(\widetilde z)+1}{2}.
\end{aligned}
\label{eq:reference_path}
\end{equation}
Here $E$ and $D$ include native normalization and RGB readout, and
the conditioning coordinates denote the exposure center. Features $H$
are taken before the transformer's latent output projection.

A spatial head $h_\phi(H,B,R)$ predicts a mean adjustment $m$, width
logits $\ell$, and coefficient logits $\alpha$. The positive mean is parameterized as
\begin{equation}
 M=\operatorname{softplus}\!\left(
 \operatorname{softplus}^{-1}(\max(B,\varepsilon_M))+m\right).
\label{eq:learned_mean}
\end{equation}
Here $\varepsilon_M>0$ keeps the inverse softplus finite at black
input values. Setting $m=0$ returns $\max(B,\varepsilon_M)$, so the
head can leave the observed intensity intact or learn a channel-wise
adjustment. Together with Eqs.~\eqref{eq:widths}
and~\eqref{eq:piecewise_curve}, these outputs define $X$. The RGB
reference $R$ supplies the head with a reconstruction of the scene
and receives its own center-image supervision. The head uses $R$
alongside the input and transformer features to estimate the exposure
parameters; the final RGB values come directly from $X$.

\begin{table*}[!t]
    \centering
    \footnotesize
    \setlength{\tabcolsep}{2.2pt}
    \renewcommand{\arraystretch}{1.12}
    \caption{\textbf{Single-image motion deblurring on four public datasets.}
    Baseline results are from Table~2 of FideDiff~\cite{liu2026fidediff}.
    The four restoration-based methods are reported for reference. Within the five generative-prior methods, \textbf{bold} marks the best score and \underline{underlining} the second best.
    LPIPS uses AlexNet.}
    \label{tab:gopro_deblurring}
    \begin{tabular*}{\textwidth}{@{\extracolsep{\fill}}ll*{4}{c}|*{5}{c}@{}}
        \toprule
        & & \multicolumn{4}{c}{Restoration-based (reference)}
        & \multicolumn{5}{c}{Generative-prior-based}\\
        \cmidrule(lr){3-6}\cmidrule(lr){7-11}
        Dataset & Metric & \shortstack{Restormer\\(2022)~\cite{zamir2022restormer}} & \shortstack{HI-Diff\\(2023)~\cite{chen2023hidiff}} & \shortstack{UFPNet\\(2023)~\cite{fang2023ufpnet}} & \shortstack{AdaRevD\\(2024)~\cite{mao2024adarevd}} & \shortstack{DiffBIR\\(2024)~\cite{lin2024diffbir}} & \shortstack{OSEDiff\\(2024)~\cite{wu2024osediff}} & \shortstack{Diff-Plugin\\(2024)~\cite{liu2024diffplugin}} & \shortstack{FideDiff\\(2026)~\cite{liu2026fidediff}} & \shortstack{\method{}\\(Ours)}\\
        \midrule
         & PSNR$\uparrow$ & 32.92 & 33.33 & 34.09 & 34.60 & 26.15 & 24.34 & 22.88 & \underline{28.79} & \textbf{29.32}\\
        GoPro & SSIM$\uparrow$ & 0.9611 & 0.9642 & 0.9686 & 0.9716 & 0.8377 & 0.8228 & 0.7798 & \underline{0.9148} & \textbf{0.9193}\\
         & LPIPS$\downarrow$ & 0.0841 & 0.0799 & 0.0764 & 0.0712 & 0.2366 & 0.1738 & 0.2332 & \textbf{0.0831} & \underline{0.0984}\\
         & DISTS$\downarrow$ & 0.0724 & 0.0710 & 0.0666 & 0.0672 & 0.1460 & 0.0834 & 0.1166 & \underline{0.0525} & \textbf{0.0495}\\
        \midrule
         & PSNR$\uparrow$ & 31.22 & 31.46 & 31.74 & 32.35 & 25.94 & 23.20 & 21.94 & \textbf{27.28} & \underline{27.24}\\
        HIDE & SSIM$\uparrow$ & 0.9423 & 0.9446 & 0.9471 & 0.9525 & 0.8216 & 0.7611 & 0.7272 & \underline{0.8775} & \textbf{0.8826}\\
         & LPIPS$\downarrow$ & 0.1082 & 0.1055 & 0.0931 & 0.0872 & 0.2091 & 0.2208 & 0.2732 & \textbf{0.1068} & \underline{0.1254}\\
         & DISTS$\downarrow$ & 0.0730 & 0.0725 & 0.0676 & 0.0666 & 0.1246 & 0.1001 & 0.1411 & \underline{0.0647} & \textbf{0.0621}\\
        \midrule
         & PSNR$\uparrow$ & 28.96 & 29.15 & 29.87 & 30.12 & 26.92 & 26.83 & 25.77 & \textbf{28.96} & \underline{28.76}\\
        RealBlur-J & SSIM$\uparrow$ & 0.8786 & 0.8898 & 0.8840 & 0.8945 & 0.7450 & 0.8004 & 0.7711 & \textbf{0.8695} & \underline{0.8660}\\
         & LPIPS$\downarrow$ & 0.1561 & 0.1470 & 0.1441 & 0.1408 & 0.2587 & 0.1793 & 0.2055 & \textbf{0.1142} & \underline{0.1263}\\
         & DISTS$\downarrow$ & 0.1112 & 0.1050 & 0.1101 & 0.1037 & 0.1599 & 0.1198 & 0.1355 & \textbf{0.0800} & \underline{0.0879}\\
        \midrule
         & PSNR$\uparrow$ & 36.19 & 36.28 & 36.25 & 36.53 & 32.60 & 33.54 & 32.64 & \underline{36.01} & \textbf{36.09}\\
        RealBlur-R & SSIM$\uparrow$ & 0.9572 & 0.9583 & 0.9528 & 0.9570 & 0.8493 & 0.9056 & 0.8496 & \underline{0.9424} & \textbf{0.9536}\\
         & LPIPS$\downarrow$ & 0.0608 & 0.0602 & 0.0615 & 0.0621 & 0.3388 & 0.1057 & 0.1422 & \textbf{0.0584} & \underline{0.0601}\\
         & DISTS$\downarrow$ & 0.0833 & 0.0814 & 0.0854 & 0.0846 & 0.2576 & 0.1322 & 0.1673 & \underline{0.0862} & \textbf{0.0832}\\
        \bottomrule
    
\end{tabular*}
\end{table*}

\subsection{Single-Image Readout}
\label{sec:readout}

At inference, we estimate $(M,d,\alpha)$ once from the single input and
return the exposure-center image
\begin{equation}
 \widehat Y=\operatorname{clip}_{[0,1]}X(1/2).
\label{eq:single_image_output}
\end{equation}
At a given pixel, the widths locate the segment containing $1/2$.
Evaluating its polynomial gives the numerator in
Eq.~\eqref{eq:decomposition}, and the duration-weighted coefficient sum
in Eq.~\eqref{eq:normalizer} supplies the denominator. The output thus
uses local appearance at the center and information from the entire
exposure. This readout requires neither a temporal sampling grid nor an
extra pass through the backbone.

Training supervises the representation at both point and interval
levels. For sampled sharp subframes $Y_i$ at times $t_i$, the point loss
compares $X(t_i)$ with $Y_i$. An interval loss compares
$\overline X_{[s,t]}$ with the empirical average of the corresponding
subframes. Two auxiliary terms compare $M$ with the blurred input $B$
and the internal reference $R$ with the center sharp target $Y_c$.
Using a pixelwise Charbonnier distance $\rho$~\cite{charbonnier1997edge},
these losses are
\begin{equation}
\begin{aligned}
 \mathcal L_{\rm point}&=\underset{i}{\operatorname{mean}}\,
             \rho\bigl(X(t_i),Y_i\bigr),\\
 \mathcal L_{\rm interval}&=\rho\bigl(\overline X_{[s,t]},\overline Y_{[s,t]}\bigr),\\
 \mathcal L_{\rm mean}&=\rho(M,B),\qquad
 \mathcal L_{\rm ref}=\rho(R,Y_c).
\end{aligned}
\label{eq:reconstruction_terms}
\end{equation}
Following feature-space supervision~\cite{johnson2016perceptual}, a frozen
perceptual network compares a sampled sharp target and its predicted
point readout. The complete objective is
\begin{equation}
\begin{aligned}
 \mathcal L={}&\mathcal L_{\rm point}+\mathcal L_{\rm interval}
              +\lambda_m\mathcal L_{\rm mean}\\
             &+\lambda_r\mathcal L_{\rm ref}
              +\lambda_p\mathcal L_{\rm perc}.
\end{aligned}
\label{eq:objective}
\end{equation}
The jointly trained reference is not an independent baseline.

\section{Experiments}
\label{sec:experiments}

We first evaluate how a model trained on GoPro transfers to three other
public test sets. We then measure the cost of restoring one image,
compare training variants under a common budget, and use matched
BlurScope exposures to examine what the temporal readout contributes.

\subsection{Datasets}
\label{sec:private_dataset}

We evaluate on four public benchmarks: GoPro~\cite{nah2017deblur},
HIDE~\cite{shen2019hide}, and RealBlur-J and RealBlur-R~\cite{rim2020realblur}.
GoPro supplies paired blurred and sharp images together with the sharp
subframes used for exposure supervision. We learn the restoration model
on its training split and evaluate on the 1,111-image test split.
HIDE contains 2,025 test pairs with prominent human motion, while the two
RealBlur benchmarks each contain 980 test pairs captured under real
imaging conditions. We evaluate transfer using one GoPro-trained model without
target-dataset fine-tuning.

We introduce \textbf{BlurScope}, a Blender-rendered dataset for examining
how restoration changes with motion, exposure, and appearance.
Its rendered collection comprises 3,840 events from 48 scene-parameter
groups, with four exposure settings per event, yielding 15,360 exposure
versions including sharp references. It covers translation, rotation,
pendulum, orbital, and figure-eight motion, with paired matte/metal
materials and soft/hard lighting. Each event provides 49 time positions
at $512\times288$ resolution. Three nonzero exposure durations are paired
with zero-duration sharp images at the same time positions, giving
single-image deblurring pairs. The scene-group split contains 2,128
training, 456 validation, 456 test, and 800 out-of-distribution events;
all derived versions of a scene group remain in one split. The latter
split introduces more extreme motion and changed camera or lighting
conditions. On BlurScope, matching scene, object motion, and center frame
lets us change the exposure while keeping the sharp target fixed.
We use these pairs to compare readouts of the same model. External
comparisons use the four public benchmarks, where published
reconstructions are available for methods released without runnable
weights for the configuration studied.
Our dataset and its description will be available at
\url{https://blurscope.netlify.app}.

\begin{figure*}[t]
    \centering
    \includegraphics[width=\textwidth]{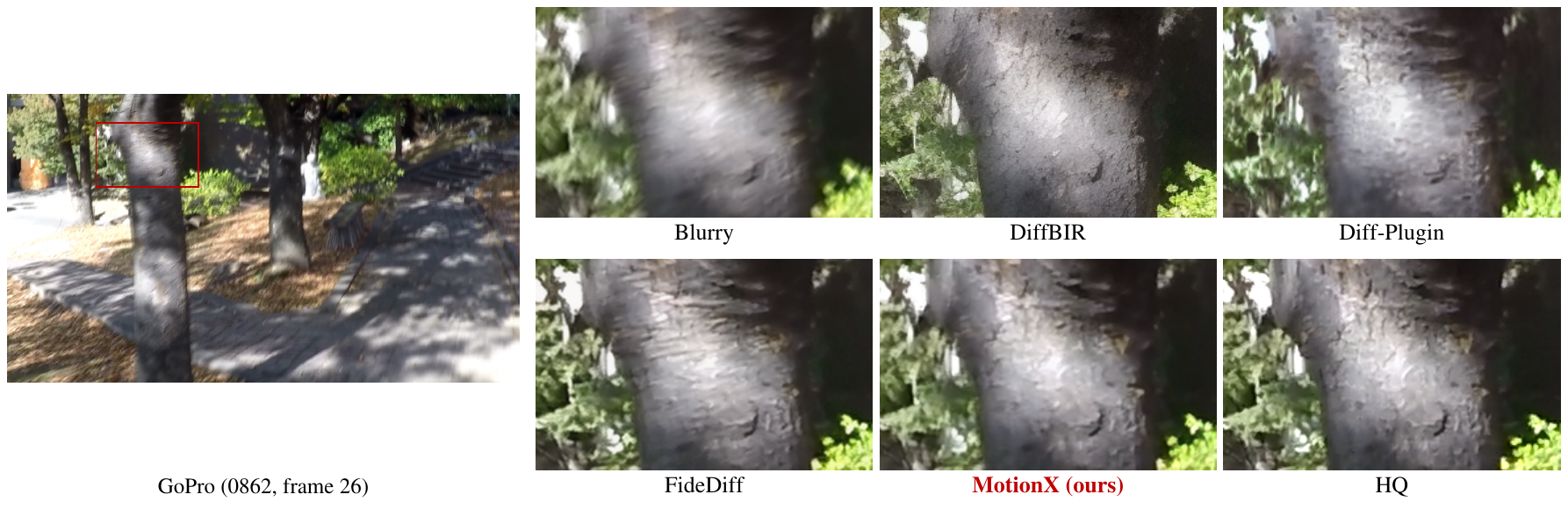}
    \caption{\textbf{GoPro.} The crops show the bark ridges and the boundary between the trunk and the background.}
    \label{fig:qualitative}
\end{figure*}

\begin{figure*}[t]
    \centering
    \includegraphics[width=\textwidth]{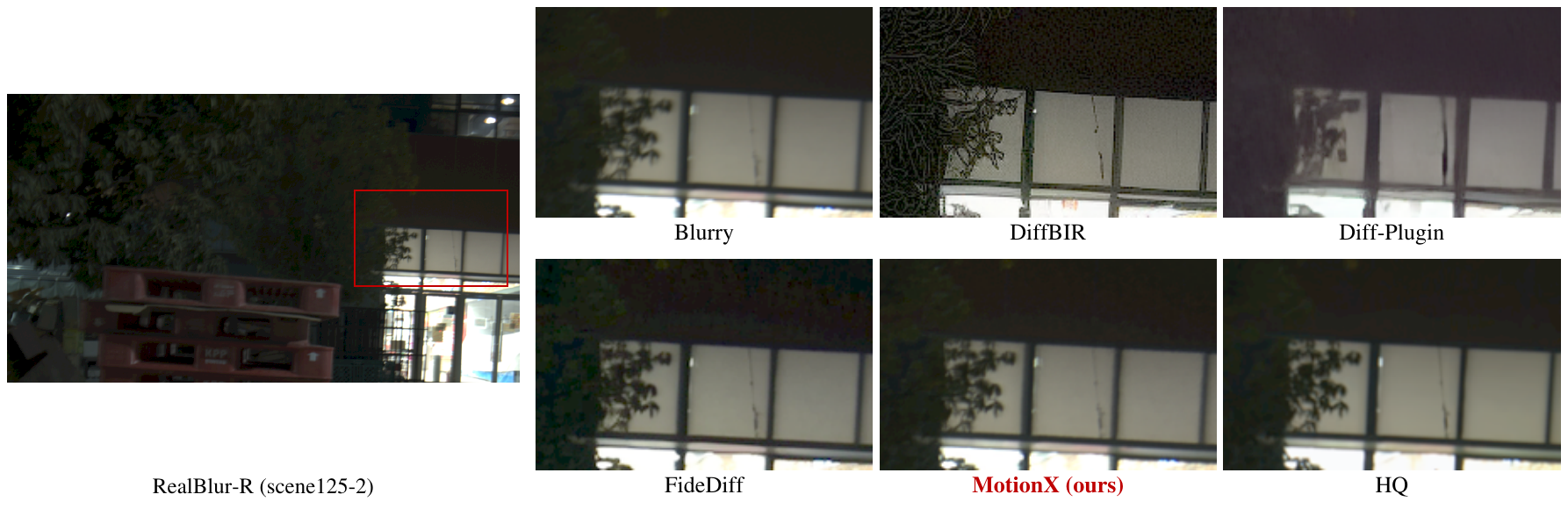}
    \caption{\textbf{RealBlur-R.} The crops show fine foliage against the window frame in scene 125.}
    \label{fig:qualitative_leaves}
\end{figure*}

\subsection{Experimental Details}
\label{sec:experimental_details}

\textbf{Training.}
We initialize the transformer from FLUX~\cite{bfl2024flux} and train it
with the exposure head while freezing the VAE. The representation uses
$K=8$ cubic segments and VGG-LPIPS perceptual supervision~\cite{simonyan2015vgg,zhang2018lpips}.
We train for 15,000 updates on eight NVIDIA L40S GPUs using AdamW~\cite{loshchilov2019adamw},
with warmup and cosine annealing~\cite{loshchilov2017sgdr}.
For the controlled comparisons, each variant starts from the same pretrained
backbone with a fresh prediction head. We train each setting once for
2,000 updates with the same batch size and crop schedule. The reference
configuration uses $K=8$ and $\lambda_p=0.25$.

\textbf{Evaluation.}
We restore one RGB image per input at native resolution and use the
dataset-specific metric operators. PSNR and SSIM~\cite{wang2004ssim}
measure fidelity; AlexNet-LPIPS~\cite{krizhevsky2012alexnet,zhang2018lpips}
and DISTS~\cite{ding2020dists} measure perceptual similarity. For
quantitative evaluation on GoPro, we average the sharp subframes in each
window, round the result to 8-bit RGB, and score the restored image
against the center frame. The GoPro visual comparisons use the
distributed blurry images. On the other public benchmarks we use the
provided image pairs. BlurScope uses three exposure durations with a
common center target, as described in Sec.~\ref{sec:controlled_diagnostics}.

\begin{table*}[!t]
\centering
\small
\setlength{\tabcolsep}{4pt}
\renewcommand{\arraystretch}{1.16}
\caption{\textbf{Early-training parameter sensitivity on GoPro.}
Each setting uses one run and the same 1,111 images. Panel (a) varies $K$ at $\lambda_p=0.25$ (\textbf{best}, \underline{second best}). Panel (b) compares the default weight with a larger weight at $K=8$.}
\label{tab:parameter_sensitivity}
\begin{minipage}[t]{0.475\textwidth}
\centering
\textbf{(a) Number of segments}\\[5pt]
\begin{tabular*}{\linewidth}{@{\extracolsep{\fill}}crrr@{}}
\toprule
$K$ & PSNR$\uparrow$ & SSIM$\uparrow$ & DISTS$\downarrow$\\
\midrule
4 & \underline{28.012} & \underline{0.8993} & 0.06614\\
8 & \textbf{28.117} & \textbf{0.9008} & \textbf{0.06268}\\
16 & 27.999 & 0.8985 & \underline{0.06275}\\
\bottomrule
\end{tabular*}
\end{minipage}\hfill
\begin{minipage}[t]{0.475\textwidth}
\centering
\textbf{(b) Increasing the perceptual weight}\\[5pt]
\begin{tabular*}{\linewidth}{@{\extracolsep{\fill}}crrr@{}}
\toprule
$\lambda_p$ & PSNR$\uparrow$ & SSIM$\uparrow$ & DISTS$\downarrow$\\
\midrule
0.25 & 28.117 & 0.9008 & 0.06268\\
0.30 & 27.857 & 0.8955 & 0.06010\\
\bottomrule
\end{tabular*}
\end{minipage}
\par\medskip

\centering
\small
\setlength{\tabcolsep}{4pt}
\renewcommand{\arraystretch}{1.23}
\caption{\textbf{Early-training component ablations on GoPro.}
All four variants use $K=8$ and $\lambda_p=0.25$. Rows (a)--(c) each remove one component from (d).
$\checkmark$/$\times$: enabled/disabled. \textbf{Bold}/\underline{underline}:
best/second-best.}
\label{tab:ablation}
\begin{tabularx}{\textwidth}{@{}l*{3}{>{\centering\arraybackslash}X}rrr@{}}
\toprule
 & \multicolumn{3}{c}{Components} & \multicolumn{3}{c}{Single-image deblurring}\\
\cmidrule(lr){2-4}\cmidrule(lr){5-7}
Variant & \shortstack{Learned\\segment widths}
 & \shortstack{Interval\\supervision}
 & \shortstack{Exposure\\term}
 & PSNR$\uparrow$ & SSIM$\uparrow$ & DISTS$\downarrow$\\
\midrule
(a) Uniform segments & $\times$ & $\checkmark$ & $\checkmark$ & 28.002 & \underline{0.8992} & \underline{0.06071}\\
(b) w/o interval supervision & $\checkmark$ & $\times$ & $\checkmark$ & 27.579 & 0.8909 & 0.06214\\
(c) w/o exposure term & $\checkmark$ & $\checkmark$ & $\times$ & \underline{28.007} & 0.8984 & \textbf{0.06039}\\
\midrule
\rowcolor{referenceblue}
\textbf{(d) Full model} & $\checkmark$ & $\checkmark$ & $\checkmark$ & \textbf{28.117} & \textbf{0.9008} & 0.06268\\
\bottomrule
\end{tabularx}
\end{table*}

\begin{figure}[t]
    \centering
    \includegraphics[width=\linewidth]{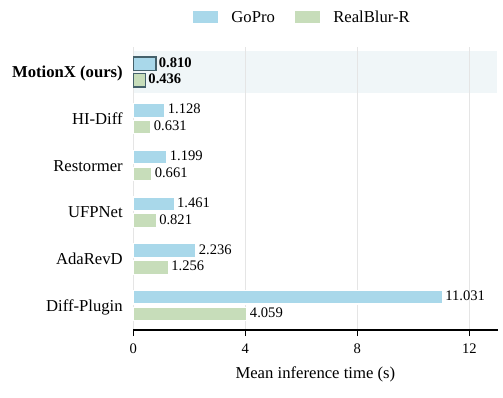}
    \caption{\textbf{Mean inference time.} Paired bars show GoPro (blue)
    and RealBlur-R (green), with a linear axis in seconds.
    MotionX has the lowest mean latency among the measured configurations.}
    \label{fig:efficiency}
\end{figure}

\subsection{Single-Image Deblurring Results}
\label{sec:quantitative_comparison}

Table~\ref{tab:gopro_deblurring} reports results for a single GoPro-trained
MotionX model across four public test sets. Baseline scores come from
FideDiff~\cite{liu2026fidediff}, including its GoPro-retrained OSEDiff,
GoPro-trained Diff-Plugin, and AdaRevD-assisted DiffBIR configurations.
The ranking compares five methods that use generative priors. Four
restoration-based methods provide a separate reference for the accuracy
attained by architectures designed for image restoration.

On GoPro, MotionX leads the generative-prior group in PSNR, SSIM, and
DISTS. Its PSNR is 0.53~dB higher than FideDiff's, while FideDiff has
the lower LPIPS (0.0831 versus 0.0984). The two fidelity metrics give
slightly different rankings on HIDE. FideDiff leads in PSNR by
0.04~dB, while MotionX has higher SSIM (0.8826 versus 0.8775) and
lower DISTS (0.0621 versus 0.0647).

The two RealBlur benchmarks distinguish the methods further. On
RealBlur-R, MotionX leads its group in PSNR, SSIM, and DISTS.
The advantage over FideDiff there is 0.08~dB in PSNR and
0.0112 in SSIM. On RealBlur-J, the order reverses: FideDiff leads in
all four metrics, followed by MotionX. In particular, its PSNR is
28.96~dB against 28.76~dB for MotionX. Across all four datasets, FideDiff gives the lowest LPIPS in
the group, whereas MotionX gives the lowest DISTS on three. These
perceptual metrics therefore favor different reconstructions even when
both use the same sharp target. The restoration-based reference columns
also show the size of the remaining fidelity gap. AdaRevD exceeds
MotionX in PSNR by 5.28~dB on GoPro and 0.44~dB on RealBlur-R.

\paragraph{Visual comparison.}
The vehicle in Fig.~\ref{fig:teaser} makes the spacing of characters and
the position of the plate border easy to check against the sharp target.
In Fig.~\ref{fig:qualitative}, the broad light-to-dark transition is
visible on the blurred trunk, but its narrow bark ridges are harder to
recover. The window in Fig.~\ref{fig:qualitative_leaves} provides a
different test: the sharp target distinguishes a fine curved line on
the pane from texture above it. DiffBIR recovers the line but also
introduces contours in the dark area. Diff-Plugin uses public weights,
FideDiff uses author-released reconstructions, and DiffBIR takes AdaRevD
outputs as input.

\subsection{Efficiency}
\label{sec:efficiency}

Figure~\ref{fig:efficiency} reports 20 single-image measurements per method
and dataset on one NVIDIA RTX A6000. MotionX has the lowest mean latency
among the six timed implementations: 0.810 s on GoPro and 0.436 s on
RealBlur-R. HI-Diff takes 1.128 s and 0.631 s, yielding speedups of
$1.39\times$ and $1.45\times$; the corresponding speedups over
Diff-Plugin are $13.61\times$ and $9.31\times$.
MotionX's median/95th-percentile times are 0.810/0.814 s and
0.436/0.438 s, respectively. Median latency is close to the mean on both datasets. This comparison
times one complete restoration, so a method that takes several internal
steps pays for each of them in the reported latency. For MotionX,
predicting all segment parameters in one pass leaves only the analytic
center readout after the backbone. The latencies measure the complete
implementations; they do not isolate the cost of individual layers. The FideDiff
release provides reconstructed images for the compared configuration
but no corresponding model weights for matched timing. Its images
contribute to the quality comparison only. OSEDiff and OSDD are also
outside the timing comparison.

\subsection{Parameter Sensitivity}
\label{sec:parameter_sensitivity}

Table~\ref{tab:parameter_sensitivity} varies one factor at a time under
the protocol in Sec.~\ref{sec:experimental_details}. At fixed perceptual
weight, eight segments give the highest PSNR and SSIM of the three
partitions. Relative to four segments, PSNR increases by 0.105 dB and
DISTS decreases from 0.06614 to 0.06268. Sixteen segments give nearly
the same DISTS as eight (0.06275) but lower PSNR (27.999 dB).

At $K=8$, raising the perceptual weight from 0.25 to 0.30 reduces
DISTS from 0.06268 to 0.06010, while PSNR falls by 0.260 dB.
The heavier perceptual loss improves DISTS at the cost of pixel fidelity under the same training budget.

\begin{table*}[!t]
\centering
\small
\setlength{\tabcolsep}{3pt}
\renewcommand{\arraystretch}{1.15}
\caption{\textbf{Readout evaluation on BlurScope.}
(a) Two readouts of the same jointly trained model.
(b) Differences by projected bounding-box vertex path length:
$\Delta$PSNR is final-minus-reference PSNR in dB, and $\Delta$DISTS is
reference-minus-final DISTS. Positive values indicate improvement. Bold marks the better score in (a). }
\label{tab:blurscope_diagnostics}
\begin{minipage}[t]{0.335\textwidth}
\centering
\textbf{(a) Two model readouts}\\[3pt]
\begin{tabular*}{\linewidth}{@{\extracolsep{\fill}}lrrr@{}}
\toprule
Readout & PSNR$\uparrow$ & SSIM$\uparrow$ & DISTS$\downarrow$\\
\midrule
Reference & 35.600 & 0.9694 & 0.1376\\
MotionX & \textbf{37.646} & \textbf{0.9786} & \textbf{0.0984}\\
\bottomrule
\end{tabular*}
\end{minipage}\hfill
\begin{minipage}[t]{0.635\textwidth}
\centering
\textbf{(b) Readout gains by motion magnitude}\\[3pt]
\begin{tabular*}{\linewidth}{@{\extracolsep{\fill}}lrrrrrrr@{}}
\toprule
Path (px) & $[0,2)$ & $[2,5)$ & $[5,10)$ & $[10,20)$ & $[20,40)$ & $[40,80)$ & $\geq80$\\
\midrule
$\Delta$PSNR & 2.786 & 2.400 & 2.037 & 1.623 & 1.222 & 0.952 & 0.712\\
$\Delta$DISTS & 0.0458 & 0.0413 & 0.0381 & 0.0351 & 0.0335 & 0.0327 & 0.0335\\
\bottomrule
\end{tabular*}
\end{minipage}
\end{table*}

\subsection{Ablation Study}
\label{sec:ablation}

Table~\ref{tab:ablation} examines learned segment widths, interval
supervision, and the exposure term. Rows (a)--(c) each remove one
component from the full model in (d), using the matched protocol
in Sec.~\ref{sec:experimental_details}. Uniform widths are used throughout
training in (a); (b) removes $\mathcal L_{\rm interval}$, and (c) removes
$\mathcal L_{\rm mean}$ while retaining a predicted mean and integral
normalization.

The full model attains the highest PSNR and SSIM among the matched
variants. Removing interval supervision produces the largest drop in
fidelity, from 28.117 to 27.579 dB in PSNR and from 0.9008 to 0.8909
in SSIM. The PSNR losses are smaller with uniform widths (0.115 dB)
or without the exposure term (0.110 dB).

DISTS gives a different ordering. All three ablations score lower than
the full model's 0.06268. Omitting the exposure term gives the lowest
DISTS (0.06039), followed by uniform widths (0.06071) and removing
interval supervision (0.06214). Of the three removals, dropping interval
supervision therefore has the largest effect on PSNR, but the smallest
effect on DISTS. A point target constrains the curve at one instant.
An interval target also constrains how much appearance can vary between
those instants while preserving their local average. That distinction
helps explain why the two forms of supervision can coexist in a model
that returns only a single center image.

\subsection{Readout Evaluation on BlurScope}
\label{sec:controlled_diagnostics}

We compare the final readout $\widehat Y$ with the internal RGB reference
$R$ from the same jointly trained model, fixing the input, shared backbone,
and weights. No adaptation to BlurScope is performed.

Evaluation covers 432 moving events from six test scene groups and 768
from eight procedural OOD groups. Four phase-diverse positions per event
and three exposure durations yield 5,184 test and 9,216 OOD inputs across
4,800 center-frame positions, each with a sharp center target. Scores
are averaged within scene groups and then equally across groups.

Relative to the jointly trained reference, the final readout in
Table~\ref{tab:blurscope_diagnostics}(a) raises PSNR by 2.046 dB and
SSIM by 0.0092, while reducing DISTS by 28.5\%. Its mean PSNR gain is
2.233 dB on the test split and 1.906 dB on procedural OOD inputs.
Since $R$ also guides the exposure head, the difference measures the
contribution of the final readout for the same input and backbone pass.

Panel (b) shows positive mean PSNR gains and DISTS reductions in all
seven motion bins. The PSNR gain decreases from 2.786 dB below two pixels
to 0.712 dB at 80 pixels or more; the latter bin contains 128 inputs from
eight scene groups. Motion magnitude here is the path traced by projected
bounding-box vertices. Only part of the frame may move, even in the largest bin.
The DISTS gain levels off at the upper end: its reduction is 0.0327 for paths in $[40,80)$ pixels and 0.0335 for paths of at least 80 pixels.
The two measures thus diverge for the longest paths.

A second test holds the predicted mean and coefficient logits fixed and
substitutes equal widths at inference. Restoring the predicted widths
raises PSNR by 1.425~dB and lowers DISTS from 0.1500 to 0.0984. This
isolates the readout's dependence on the learned partition. The
separately trained uniform-width variant in Table~\ref{tab:ablation}
answers a different question because its coefficients can adapt during
training. Appendix~\ref{app:diagnostics} gives the matched measurements
and the blurred input's scores. That input is already close to the
sharp target on these whole-image metrics, particularly at short exposures.

\section{Conclusion}
\label{sec:conclusion}

MotionX learns a temporal description of appearance from one blurred
image. The same piecewise function explains interval averages during
training and returns the center image at inference. Its learned widths
allocate time to local changes, and analytic normalization preserves
the predicted exposure mean.

Among the five generative-prior methods, MotionX achieves the lowest
DISTS on three datasets and FideDiff leads on all four metrics on
RealBlur-J. One backbone pass suffices at the tested resolutions.
Training without interval targets reduces test fidelity, and replacing
the learned widths at inference reduces the accuracy of the center
readout on BlurScope. One remaining
difficulty is the behavior at a learned boundary. As a boundary moves
across the center time, the readout can switch between independently
parameterized segments. Controlling that transition while preserving a
sharp change at an occlusion is a natural direction for stronger motion.

\section*{LLM Usage Statement}
The authors used a language model to revise sentence structure and
improve readability. They checked the terminology, notation, and reported
results and take responsibility for the final text.

\clearpage
\appendix
\setcounter{equation}{0}
\setcounter{figure}{0}
\setcounter{table}{0}
\renewcommand{\theequation}{S\arabic{equation}}
\renewcommand{\thefigure}{S\arabic{figure}}
\renewcommand{\thetable}{S\arabic{table}}
\renewcommand{\theHequation}{supp.\arabic{equation}}
\renewcommand{\theHfigure}{supp.\arabic{figure}}
\renewcommand{\theHtable}{supp.\arabic{table}}
\newcommand{\appavg}[2]{\overline X_{[#1,#2]}}
\section*{Appendix}

\section{Evaluating an exposure interval}
\label{app:interval}
The point and interval losses in Sec.~\ref{sec:readout} query the same appearance curve. A point falls in one segment, whereas an interval may contain part of one segment and all of another. We give the closed-form integral for this second case and a scalar example that distinguishes the interval average from the center value.

\subsection{Integration in local coordinates}
Fix one pixel and one color channel, and suppress their indices. Let $b_{k-1}$ and $b_k$ denote the boundaries of segment $k$ and $d_k=b_k-b_{k-1}$ its width. Within that segment, Eq.~\eqref{eq:piecewise_curve} becomes
\begin{equation}
 q(t)=\sum_{j=0}^{J}a_{k,j}\mathcal B_j^J(u),
 \qquad u=\frac{t-b_{k-1}}{d_k}.
\end{equation}
Here $\mathcal B_j^J$ is a degree-$J$ Bernstein basis function and $a_{k,j}$ is its positive coefficient. An antiderivative that vanishes at the left endpoint is
\begin{equation}
 F_j(u)=\frac{1}{J+1}\sum_{r=j+1}^{J+1}\mathcal B_r^{J+1}(u).
 \label{app:eq:primitive}
\end{equation}
Differentiating the sum cancels adjacent terms and gives $F'_j(u)=\mathcal B_j^J(u)$. At the right endpoint, the only nonzero term in the sum is $\mathcal B_{J+1}^{J+1}(1)=1$, so $F_j(1)=1/(J+1)$. Converting local time back to exposure time gives
\begin{equation}
 Z=\int_0^1 q(v)\,\mathrm{d}v
 =\frac{1}{J+1}\sum_{k=1}^K d_k \sum_{j=0}^J a_{k,j}.
 \label{app:eq:total}
\end{equation}
The factor $d_k$ is essential because a wide segment occupies more of the exposure than a narrow segment with the same coefficients. For the cubic representation, Eq.~\eqref{app:eq:primitive} has degree four.

\subsection{Partial segments and interval boundaries}
For $0\le s<t\le1$, first map each endpoint $v\in\{s,t\}$ to the local coordinate of segment $k$, clamped to its support,
\begin{equation}
 u_k(v)=\min\!\left\{1,\max\!\left\{0,\frac{v-b_{k-1}}{d_k}\right\}\right\}.
\end{equation}
For a segment wholly inside the query the two coordinates are zero and one. For a segment outside the query they are equal, so the segment contributes zero. For a partially covered segment the coordinates delimit the overlap.

\newpage
Let $\Delta F_{k,j}=F_j(u_k(t))-F_j(u_k(s))$. Summing the overlaps and dividing by the interval length gives
\begin{equation}
 \appavg{s}{t}=\frac{M}{Z(t-s)}
     \sum_{k=1}^K d_k\sum_{j=0}^J a_{k,j}\,\Delta F_{k,j}.
 \label{app:eq:interval}
\end{equation}
The formula also holds if $s$ or $t$ lies exactly on a boundary. For a zero-duration query we evaluate $X(s)$ directly, following the boundary convention in Sec.~\ref{sec:piecewise}.

\begin{center}
\begin{minipage}{\linewidth}
\centering
\includegraphics[width=\linewidth]{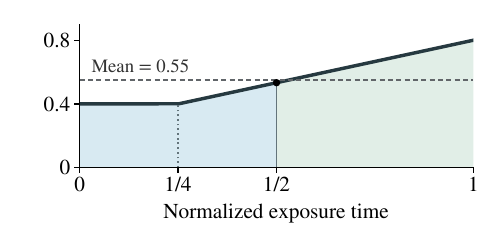}
\captionof{figure}{\textbf{A center value and two interval averages.} The curve stays at $0.4$ until $t=1/4$ and rises linearly to $0.8$. The dot marks the center value, $0.5333$. The shaded half-exposures have means $0.4333$ and $0.6667$. Their average gives the full-exposure mean of $0.55$ (dashed line).}
\label{app:fig:interval}
\end{minipage}
\end{center}

\subsection{Identities of the readout}
\paragraph{Exposure mean.} Over $[0,1]$ the sum in Eq.~\eqref{app:eq:interval} reduces to $Z$, recovering $\appavg{0}{1}=M$. Figure~\ref{app:fig:interval} shows why the center image may differ from the exposure mean even when the curve is continuous.

\paragraph{Interval additivity.} Splitting an interval at $s<h<t$ preserves its integral. The two averages therefore combine in proportion to the lengths of the subintervals,
\begin{equation}
\begin{aligned}
 (t-s)\appavg{s}{t}={}&(h-s)\appavg{s}{h}\\
                       &+(t-h)\appavg{h}{t}.
\end{aligned}
\end{equation}
Both this identity and the exposure-mean constraint apply before clipping the RGB output. In particular, clipping the point values before averaging can lower the mean of a channel when part of its curve exceeds one. This is why the main text states the integral constraint for $X$ and applies clipping to the displayed center image.

\paragraph{Coefficient scaling.} Adding the same constant to all logits at a pixel and channel multiplies $q$ and $Z$ by the same factor. Subtracting the largest logit before exponentiating uses this invariance to bound each exponential by one while preserving every readout.

\clearpage
\section{Paired readout diagnostics on BlurScope}
\label{app:diagnostics}
Section~\ref{sec:controlled_diagnostics} compares the center readout with a jointly trained RGB reference. Here we examine two sources of variation separately. We first vary the exposure of the input to the model, then hold the input fixed and vary the segment widths used in the readout.

\subsection{Changing the exposure at a fixed scene position}
Motion metadata identifies four phase-diverse positions among the 49 rendered frames of each moving event. At each position, the three exposure ratios ($1/8$, $1/2$, and one frame period) share the same sharp center target. Thus each target contributes one observation to each column of Table~\ref{app:tab:duration}. The test split contributes 1,728 positions from 432 events and six scene groups. The procedural OOD split contributes 3,072 positions from 768 events and eight groups.

We normalize the 16-bit RGB values to $[0,1]$ and evaluate at the native $512\times288$ resolution. We average image scores within each scene group, then give the 14 groups equal weight. In particular, let $m_{g,i}(e)$ be the metric for position $i$ in group $g$ at exposure ratio $e$. If $n_g$ positions are available in that group, an entry in the duration table has the form
\begin{equation*}
 \frac{1}{14}\sum_{g=1}^{14}\frac{1}{n_g}\sum_{i=1}^{n_g}m_{g,i}(e).
\end{equation*}
The same positions and group weights appear in every column, so changing the exposure cannot change the mixture of scenes.

\begin{center}
\begin{minipage}{\linewidth}
\centering
\captionof{table}{\textbf{Exposure duration at matched positions.} Each column uses the same 4,800 center targets. The input row scores the blurred image against its sharp target.}
\label{app:tab:duration}
\small
\begin{tabular*}{\linewidth}{@{\extracolsep{\fill}}lrrr@{}}
\toprule
Exposure / frame period & $1/8$ & $1/2$ & $1$\\
\midrule
\multicolumn{4}{@{}l}{\textit{PSNR (dB)} $\uparrow$}\\
Input & 56.576 & 45.350 & 40.824\\
Internal reference & 36.484 & 35.593 & 34.723\\
MotionX & 39.099 & 37.563 & 36.276\\
\midrule
\multicolumn{4}{@{}l}{\textit{DISTS} $\downarrow$}\\
Input & 0.0099 & 0.0339 & 0.0502\\
Internal reference & 0.1347 & 0.1369 & 0.1412\\
MotionX & 0.0913 & 0.0986 & 0.1053\\
\bottomrule
\end{tabular*}
\end{minipage}
\end{center}

From the shortest to the longest exposure, the PSNR gain over the internal reference falls from 2.615 to 1.553 dB. DISTS favors the center readout at all three durations. At each duration, the rendered input is closer to the sharp target on both whole-image metrics than either model output. The gap is largest at the shortest exposure, where the blurred input itself reaches 56.576 dB.

\newpage
\subsection{Changing the widths at a fixed input}
For this comparison, one execution of the prediction head fixes the mean $M$ and coefficient logits $\alpha$ for each input. We read the center twice. The first evaluation uses the predicted widths. The second sets every width to $1/K$ and recomputes both the segment boundaries and the integral $Z$ in Eq.~\eqref{app:eq:total}.

The substitution affects two parts of the model. Moving the boundaries changes which segment contains $t=1/2$ or where the center falls within that segment. Changing the widths also changes the area contributed by each segment to $Z$. Recomputing the integral holds the predicted full-exposure mean fixed in both evaluations. Using the original normalizer with the substituted widths would generally break that constraint.

\begin{center}
\begin{minipage}{\linewidth}
\centering
\captionof{table}{\textbf{Segment widths at inference.} Both center predictions use the same input, network parameters, mean and coefficient logits. Bold marks the better of the two readouts.}
\label{app:tab:widths}
\small
\begin{tabular*}{\linewidth}{@{\extracolsep{\fill}}lrr@{}}
\toprule
Metric & Uniform widths & Predicted widths\\
\midrule
PSNR (dB) $\uparrow$ & 36.221 & \textbf{37.646}\\
SSIM $\uparrow$ & 0.9680 & \textbf{0.9786}\\
Alex-LPIPS $\downarrow$ & 0.0546 & \textbf{0.0276}\\
DISTS $\downarrow$ & 0.1500 & \textbf{0.0984}\\
\bottomrule
\end{tabular*}
\end{minipage}
\end{center}

The width comparison yields mean PSNR gains of 1.477 dB on the test split and 1.386 dB on the procedural OOD split. To recover the pooled difference, each scene group receives the same weight as in Table~\ref{app:tab:duration}. With six test groups and eight OOD groups, the weighted average is
\begin{equation*}
 \frac{6(1.477)+8(1.386)}{14}\simeq 1.425\;\text{dB}.
\end{equation*}
This average counts each group once, regardless of its event count. Each event contributes four sampled positions at each of the three exposure durations.

\paragraph{Relation to training ablations.} In the uniform-width training ablation (Table~\ref{tab:ablation}), the other parameters can adapt to an equal partition throughout optimization. Here those parameters stay fixed, which isolates the effect of changing the partition used by an already trained readout. The coefficient values still have an order within each segment. Reassigning segment lengths changes the times at which that learned pattern appears. Thus a drop under substitution measures the dependence of this model on the widths it predicted for those coefficients. The experiment does not identify a unique physical partition of the exposure.

\end{document}